\documentclass[10pt,twocolumn,letterpaper]{article}

\usepackage[pagenumbers]{cvpr}

\usepackage{cuted}
\usepackage{tabularx}

\makeatletter
\patchcmd{\@maketitle}{\vskip .375in}{\vskip .1in}{}{\PackageError{arxiv-layout}{Title top-spacing patch failed}{}}
\patchcmd{\@maketitle}{\vspace*{24pt}}{\vspace*{10pt}}{}{\PackageError{arxiv-layout}{Title-author spacing patch failed}{}}
\patchcmd{\@maketitle}{\vskip .5em}{\vskip .25em}{}{\PackageError{arxiv-layout}{Author bottom-spacing patch failed}{}}
\patchcmd{\@maketitle}{\vspace*{12pt}}{\vspace*{4pt}}{}{\PackageError{arxiv-layout}{Title bottom-spacing patch failed}{}}
\makeatother

\definecolor{cvprblue}{rgb}{0.21,0.49,0.74}
\usepackage[breaklinks,colorlinks,allcolors=cvprblue]{hyperref}

\def\confName{CVPR}
\def\confYear{2027}

\title{Who Says What? \\Controlling Speaker Assignment
 in Joint Audio-Video Generation}

\author{%
Yu Wang\textsuperscript{1}\quad Juhyung Ha\textsuperscript{1}\quad Frangil M Ramirez\textsuperscript{1}\\
Chaoqi Zhang\textsuperscript{1}\quad Manikya Venkata Gnaneswar Villuri\textsuperscript{2}\quad David J. Crandall\textsuperscript{1}\\[2pt]
{\small \textsuperscript{1}Indiana University Bloomington\quad
\textsuperscript{2}State University of New York at Stony Brook}\\
{\footnotesize\ttfamily \{yw173,juhha,fraramir,cz42,djcran\}@iu.edu}\\
{\footnotesize\ttfamily gnaneswar.villuri@stonybrook.edu}
}

\begin{document}
\maketitle
\begin{strip}
\centering
\includegraphics[width=\linewidth]{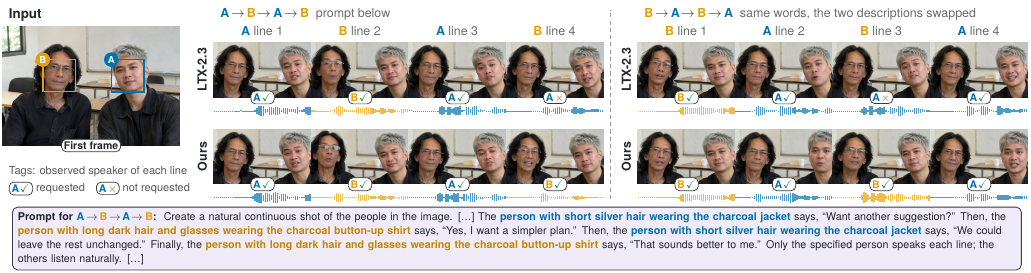}
\captionsetup{hypcap=false}
\captionof{figure}{\textbf{Fluent dialogue can violate speaker assignments.}
The input is a first frame and a text prompt that describes each speaker and assigns every line; the B$\rightarrow$A$\rightarrow$B$\rightarrow$A script has the same words with the two descriptions swapped.
The unmodified joint audio--video generator (LTX-2.3) speaks every line fluently but gives one person, A, three of the four lines under both scripts.
Our training-free method follows both assignments.
Frames are taken at the temporal midpoint of each line with one fixed crop; tags give the speaker observed by our automatic evaluator (\cref{sec:benchmark}), and the waveform below is that line's audio colored by the observed speaker.
All four clips are from the test set scored in \cref{tab:main_results}.}
\label{fig:teaser}
\captionsetup{hypcap=true}
\end{strip}

\begin{abstract}
Joint audio-video generators can produce coherent conversations while assigning lines to the wrong people, even when the script explicitly specifies which person in the input image should speak each line. We address this gap by grounding the same speaker assignments in both visual states and textual contrasts.
Visual references derived from the first frame depict the designated characters speaking while the others listen.
Contrastive script guidance reinforces these roles by comparing the requested script with a counter-script that reallocates the same lines.
Together, these conditions redirect a pretrained generator during sampling, without task-specific training, supplied speech, or a driving video.
We apply references locally in space and time, and on LTX use audio-to-text attention to place them within the ongoing generation.
We construct a benchmark with paired scripts that keep the input image and spoken words fixed while changing speaker assignments.
On LTX, joint conditioning improves whole-script adherence by 75\% and increases the rate of satisfying both assignments by a factor of 3.3 relative to native generation.
It also follows scripts for which both individual components misassign the same line, while retaining comparable measured motion and audiovisual synchronization.
On the MOVA model, the method improves per-line speaker adherence by 13.2\% relative to native generation, extending speaker control to a second backbone.
\end{abstract}
    
\section{Introduction}
\label{sec:introduction}

Joint audio-video generative models, such as LTX, MOVA, and Ovi ~\cite{hacohen2026ltx2, mova2026, low2025ovi}, can generate videos of people having conversations, including synthesizing both speech and corresponding facial movements. Given a static image of people and a script
specifying what each person should say,
these models try to generate a 
realistic video with accurate speech and
synchronized motion. 
But there is a surprising
problem: these methods do not necessarily
follow the script's speaker assignments. For example,
even when the script explicitly alternates
between two people, the 
model may let one person dominate a conversation. As shown in \cref{fig:teaser}, the model
may even produce nearly the same speaker
assignments when the requested roles are reversed.
The resulting video may look and sound 
convincing, but it is not the conversation that
the user requested. 

In this paper, we 
study how to improve control over speaker assignments in joint audio-video generation. 
Given an initial image and a script  identifying
each speaker through a natural-language description,
our goal is to generate both the audio and video
while ensuring that each line is spoken
by the requested person 
while preserving the model's freedom to generate voices, expressions, timing, and natural movement.
We hypothesize that these errors arise primarily because the models' learned priors can outweigh explicit speaker assignments. To strengthen grounding in the requested assignments, we reinforce them through both visual and textual conditioning. The visual references are automatically generated from the first frame using a pretrained portrait editor~\cite{guo2024liveportrait}: the designated speaker's mouth is opened and the other characters' mouths are closed, with their appearance and positions retained.
Contrastive script guidance reinforces the speaker assignments by comparing the model's predictions for the requested script and a counter-script that assigns the same lines to different speakers.
We combine both conditions during sampling with the generator frozen.

Using static references requires preserving natural movement and aligning them with the generated speech. We retain only face regions and limit each reference to the time window of its line, guiding speaker activity without prescribing the full scene's pose. On LTX, we use audio-to-text attention during denoising to estimate when each line will be spoken and place its reference accordingly, without user-provided timestamps.

We construct a benchmark\footnote{The benchmark will be made publicly available.} with 240 multi-person images forming 1,080 image--script inputs, each combining a first frame with a script specifying who says each line. Paired scripts keep the image and spoken words fixed while changing speaker assignments.
On LTX, our method improves whole-script adherence from 15.5\% to 27.1\% and
increases the rate of satisfying both assignments for the same image and dialogue by a factor of  3.3, both relative to native generation. Our method also improves per-line speaker adherence on MOVA by 13.2\% relative to native MOVA.
Ablation experiments demonstrate that 
visual references and contrastive script
guidance provide complementary benefits,
including cases where neither component
succeeds individually.
Our contributions are as follows:
\begin{itemize}
    \item We introduce a training-free method that combines visual references with contrastive script guidance to control speaker assignments from a first frame and a script, without target audio or user-provided timestamps.

    \item We construct a benchmark for multi-person dialogue generation
    whose paired scripts distinguish responsiveness to specified speaker
    assignments from the generation of a plausible conversation.

    \item We demonstrate improved adherence to scripted speaker assignments on LTX and MOVA. On LTX, the combined method also corrects speaker-assignment errors that persist with either visual references or contrastive script guidance alone.

\end{itemize}

\section{Related work}
\label{sec:related_work}
\vspace{4pt}\noindent
\textbf{Joint audio-video generation.} Joint audio-video generation draws on diffusion and flow modeling~\cite{ho2020denoising,lipman2023flowmatching} and advances in latent generative architectures~\cite{rombach2022latentdiffusion,peebles2023dit}.
Approaches include diffusion models with coupled denoisers and synchronization objectives~\cite{ruan2023mmdiffusion,liu2026javisditpp,hu2026harmony} and autoregressive multimodal models~\cite{kondratyuk2024videopoet}.
Models including LTX-2, Ovi, and MOVA generate speech and visible motion from text and images~\cite{hacohen2026ltx2,low2025ovi,mova2026}. Our focus is whether the depicted participants follow the requested speaker assignments.
DreamID-Omni~\cite{guo2026dreamidomni} uses task-specific training and paired character-image and voice references to address speaker confusion in dialogue generation.
MAVIN~\cite{liu2026mavin} learns multi-shot narrative generation from structured scripts with planned dialogue intervals and optional character references. Our method instead derives visual references from a shared first frame to specify who should speak, without task-specific training, supplied voice samples, or timed dialogue instructions.

Soundwich~\cite{ning2026soundwich} provides training-free control of sound-source attribution by generating separate audio stems associated with visible entities.
Its separate stems support independent sound editing, whereas our goal is script adherence in a shared audiovisual output, controlled through visual references and contrastive script guidance without maintaining a generation trajectory for each source.

\vspace{4pt}\noindent
\textbf{Controllable video generation.} Controllable image and video generation uses spatial and temporal conditions, including layouts, sketches, depth, and structural sequences~\cite{zhang2023controlnet,li2023gligen,wang2023videocomposer,zhang2024controlvideo}.
Image references also specify subject appearance in video generation~\cite{jiang2024videobooth,chen2024disenstudio, chen2026dancetogether}; we use visual references as inference-time activity conditions for characters already present in the first frame, without subject-specific fitting.
MultiTalk and Bind-Your-Avatar animate multiple people from supplied speech streams~\cite{kong2025multitalk,huang2026bindyouravatar}.
Those streams already specify dialogue content, timing, and voices. Our task requires generating them together with the video while following textual speaker assignments.
Training-free methods manipulate attention and internal features to control image content and layout~\cite{hertz2023prompttoprompt,tumanyan2023plugandplay,chefer2023attendandexcite,epstein2023selfguidance}, while video methods control object trajectories~\cite{jain2024peekaboo,huang2025imzero} and support region-specific edits~\cite{yang2025videograin}.
Our control instead concerns participation in newly generated dialogue.
Contrastive Guidance~\cite{wu2024contrastive} isolates attribute and relation changes in image synthesis through contrasting prompts.
We adopt this principle for contrastive script guidance, retaining the spoken words while changing  speakers.
TimeSteer~\cite{zhou2026timesteer} uses audio-to-text attention to locate utterances and retimes audiovisual latents to meet requested intervals.
Our LTX-based implementation uses attention-derived timing to place visual references rather than retime audiovisual latents.

\section{Methodology}
\label{sec:method}

\begin{figure*}[t]
\centering
\includegraphics[width=\textwidth]{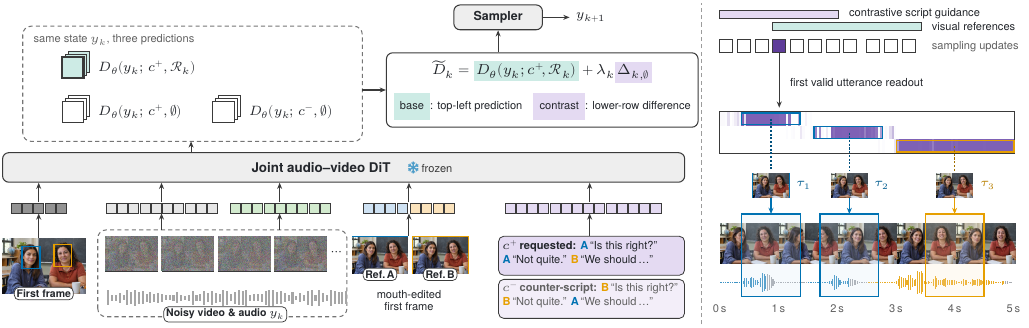}
\caption{
\textbf{Training-free speaker control}, illustrated for an A, A, B script.
\emph{Left:} three predictions at the same state $y_k$ combine visual references with contrastive script guidance.
The counter-script $c^-$ preserves the words of $c^+$ but changes their speakers.
Their prediction difference, computed without additional references, is added to the prediction using $c^+$ and the visual references; $\varnothing$ retains the first-frame condition.
\emph{Right:} on LTX, audio-to-text attention estimates when each line will be spoken. Once valid, these estimates determine the reference times for the remaining sampling updates.
The attention heat map is normalized per line; boxes mark the intervals, and dashed lines locate their midpoints $\tau_j$.
The shaded windows below indicate when generated video and audio can read the reference face tokens.
Waveform colors identify the observed speakers.}
\label{fig:method}
\end{figure*}

Given an initial frame $I$ containing multiple people and an ordered script
$\mathcal S=\{(p_j,\ell_j)\}_{j=1}^{J}$, we generate a video and audio track in which the character described by $p_j$ speaks line $\ell_j$ while the others listen.
$J$ is the number of lines, and $j$ indexes their order.
Each $p_j$ identifies a visible character through a natural-language description of appearance, position, or relations to visible objects or people, and $\ell_j$ contains that character's spoken words. \textit{No face boxes or identity labels are supplied, nor are any audio or video clips or timestamps. }
Our method expresses the same speaker assignments through visual references and contrastive script guidance, then combines them during sampling with the generator frozen (\cref{fig:method}).

\subsection{Joint visual and textual conditioning}
\label{sec:method_combination}

\vspace{4pt}\noindent
\textbf{Visual references.}
We associate the script's character descriptions with faces in the first frame using a face detector and Gemma~3~\cite{team2025gemma}.
LivePortrait~\cite{guo2024liveportrait} then opens the designated speaker's mouth and closes the other characters' mouths while retaining their appearance, poses, and spatial arrangement.
Each line receives the corresponding edited image; lines assigned to the same character reuse that image at different times.
These references connect the script's character descriptions to visible speaking and listening states of the people in the first frame, while the generator produces the voices and dynamic articulation.

\vspace{4pt}\noindent
\textbf{Contrastive script guidance.}
We construct a counter-script that changes the speaker assignments while retaining the spoken words and scene description. Keeping the words fixed makes the comparison concern who delivers the dialogue rather than what dialogue to generate. 
For example, an ABA script uses references showing A, B, and A speaking, whereas its counter-script assigns the same lines to B, A, and B.
Let $c^+$ and $c^-$ encode the requested script and its counter-script.

Let $y_k\equiv y_{t_k}$ denote the joint video--audio latent state at sampling update $k$, with normalized flow time $t_k\in[0,1]$ increasing from noise to clean data.
We write $D_\theta^m(y_k,t_k;c,\mathcal R_k)$ for the clean-latent prediction of the model with frozen parameters $\theta$, where $m=v$ denotes video and $m=a$ denotes audio.
Here, $c$ is the encoded text condition and $\mathcal R_k$ contains the additional visual reference tokens active at update $k$.
The original first-frame condition is always retained and omitted from the notation: setting $\mathcal R_k=\varnothing$ gives the prediction conditioned on the first frame and text alone.
We evaluate both scripts at the same state and compute
\begin{equation}
\begin{aligned}
\Delta_{k,\varnothing}^m
&=D_\theta^m(y_k,t_k;c^+,\varnothing)\\
&\quad-D_\theta^m(y_k,t_k;c^-,\varnothing).
\end{aligned}
\label{eq:script_contrast}
\end{equation}
We omit the additional references from both predictions because they depict the requested assignments and would conflict with the counter-script.

\vspace{4pt}\noindent
\textbf{Combining the conditions.}
We add this script contrast to the model's prediction conditioned on the requested script and visual references:
\begin{equation}
\widetilde D_k^m
=D_\theta^m(y_k,t_k;c^+,\mathcal R_k)
+\lambda_k\Delta_{k,\varnothing}^m.
\label{eq:combined_prediction}
\end{equation}
The coefficient $\lambda_k$ controls the strength of contrastive script guidance and is shared by video and audio.
MOVA additionally retains its native classifier-free guidance~\cite{ho2022classifierfree}; Appendix~A gives the full expression and both models' guidance schedules.
The original sampler uses $\widetilde D_k^m$ to update the generated video and audio latents, leaving the first frame and additional reference inputs outside this update.

\subsection{Applying visual references during generation}
\label{sec:method_references}

The references should guide speaking activity without prescribing the entire scene's pose throughout the video.
We encode each complete reference image and retain only latent tokens from the face neighborhoods of the designated speaker and the other characters, preserving their spatial coordinates.
These tokens are appended as conditions; they do not replace output frames or fix their content.

Let $r_j$ denote the retained clean reference latents and $\sigma_k=1-t_k$.
At sampling update $k$, we supply
\begin{equation}
r_{j,k}=(1-\eta\sigma_k)r_j+\eta\sigma_k\epsilon_j,
\label{eq:reference_path}
\end{equation}
where $\eta=1/4$ and $\epsilon_j$ is standard Gaussian noise held fixed within each sampling stage; the supplied noise level is $\eta\sigma_k$.
These inputs are reconstructed at each update, while their features evolve through attention to the generated video and audio.

We also restrict when and where the generated content can attend to these references.
Let $\tau_j$ denote the reference time for line $j$ in the output clip, measured in seconds. We use $\tau_j$ to set the reference tokens' temporal positional encodings.
Generated video and audio tokens can attend to reference $j$ only within a time window around $\tau_j$.
This limits direct access to each speaking state to the part of the conversation where its line is expected.
Reference tokens also attend to the video tokens being generated and to audio tokens within the same time window.
Adding references does not alter which video and audio tokens can attend to one another.
Appendix~A specifies the time windows and attention connections for each backbone.

\subsection{Placing references without timestamps}
\label{sec:method_timing}

The script specifies line order, but the timing of the generated speech is not known in advance.
We determine reference times from emerging speech on LTX and from script word counts on MOVA, without user-provided timestamps or a separately generated draft.

\vspace{4pt}\noindent
\textbf{Reading emerging speech on LTX.}
Let $u$ denote time within the output clip, distinct from sampling time $t_k$.
For the text-token indices $\mathcal T_j$ of line $j$, we sum the attention from each audio token to that line's words:
\begin{equation}
s_j^{(k)}(u)=\sum_{q\in\mathcal T_j}A^{(k)}(u,q),
\label{eq:utterance_readout}
\end{equation}
Here, $A^{(k)}(u,q)$ is the attention weight from the audio token at clip time $u$ to text token $q$ at update $k$, measured in a selected layer and head.
For each line, we take the interval spanning audio tokens whose scores reach at least half the line's peak, then use its midpoint to set $\tau_j$ on the video time grid.
We activate the references once all intervals have positive duration, follow the script order without overlap, and map to distinct reference frames in that order.
The resulting reference times $\tau_j$ remain fixed for the remaining sampling updates.
Until then, generation uses the first frame and contrastive script guidance.
If no valid readout is obtained by the end of the first sampling stage, we use the word-count schedule below.

\vspace{4pt}\noindent
\textbf{Scheduling from the script on MOVA.}
We divide the clip duration among lines in proportion to their word counts and place each reference at its interval midpoint on the video time grid.
The interval also determines which generated video and audio tokens can attend to that reference.
This schedule makes references available from the first sampling update.

\section{Experiments}
\label{sec:experiments}

We test whether visual references and contrastive script guidance improve control over who speaks each line.
Paired scripts change the speaker assignments while holding the image and dialogue fixed.
We first evaluate complete conversations and the contribution of each component on LTX, then test transfer of speaker control to MOVA.
Exact transcripts, motion, and audiovisual synchronization are measured separately from the speaker measures.

\subsection{Benchmark and evaluation}
\label{sec:benchmark}

\begin{figure*}[t]
\centering
\includegraphics[width=\textwidth]{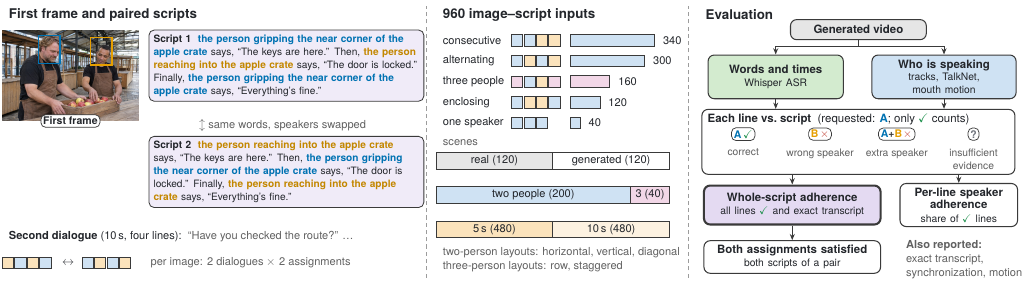}
\caption{\textbf{Benchmark inputs and evaluation.}
\emph{Left:} each first frame comes with two dialogues, three lines for 5\,s and four lines for 10\,s. Each dialogue is used in two scripts with different speaker assignments, giving four image--script inputs per frame.
Characters are named only by natural-language descriptions; A/B/C are evaluation labels.
\emph{Middle:} speaker arrangements and composition of the 960 main inputs.
\emph{Right:} transcripts and visible speaking evidence are compared with the script line by line.
Whole-script adherence is the task endpoint; the other measures are reported separately.}
\label{fig:benchmark}
\end{figure*}

\vspace{4pt}\noindent
\textbf{Benchmark construction and splits.}
Each benchmark input consists of a first frame and a script specifying who says each line.
The benchmark contains 240 first frames: 120 from real videos in MSDWild~\cite{liu2022msdwild} and AVA-ActiveSpeaker~\cite{roth2020ava}, and 120 generated images.
Two hundred frames depict two people in horizontal, vertical, or diagonal layouts, and 40 depict three people.
We use 60 dialogues, each an ordered sequence of spoken lines. Each frame is paired with two dialogues: one with three lines for a 5-second clip and one with four lines for a 10-second clip.
For each image and dialogue, we construct two scripts that assign the same lines to different characters in the image. We call these two scripts, evaluated with the same first frame, a \emph{script pair}.
The 240 images, two dialogues per image, and two scripts per dialogue yield 960 main image--script inputs.
By speaker arrangement, two-person scripts are \emph{one speaker}, \emph{alternating} (no consecutive repeat), \emph{enclosing} (a consecutive repeat with matching first and last speakers, \eg ABBA), or \emph{consecutive} (other repeats, \eg AABB); scripts for three-person scenes form one group.
Scripts identify speakers by appearance (e.g., “the person wearing the green vest”), image position (e.g., “the person on the left”), or visible relations to objects or other people (e.g., “the person holding the brown drink”). Annotated identities and face boxes are used only for evaluation.
For 60 images, we add two script variants to test changes in character descriptions and individual speaker assignments. The first describes the same speakers in different terms, such as replacing ``the person wearing the dark cap and green vest'' with ``the person on the left.'' The second reassigns a single line. These 120 additional image--script inputs bring the benchmark total to 1,080.

A \emph{source family} groups images that share an original video, a recurring person or scene, or a generated parent image.
We split by source family into 216 development and 864 test inputs.
The test split covers 192 images from 182 source families and contains 768 main inputs (384 script pairs), plus 48 inputs of each additional type.
Its 432 three-line and 432 four-line scripts contain 3,024 dialogue lines in total.
Aggregate results use all 864 test inputs; both-assignment results use only the 384 script pairs in the main test set.

\vspace{4pt}\noindent
\textbf{Task measures.}
We transcribe the generated speech and track visible speaking activity, then compare this evidence with the requested script.
Whisper~\cite{radford2023whisper} supplies transcripts and word times.
We track the people shown in the first frame using face and body cues, then use TalkNet~\cite{tao2021someone} to detect who is speaking during each line.
A mouth-motion check identifies silent characters whose tracked mouths stay still throughout a line.
The evaluator records all detected speakers, including multiple people within the same line.
\emph{Exact transcript} requires the transcript to match the dialogue word for word after lowercasing and removing punctuation.
\emph{Whole-script adherence} requires every line to be spoken by its requested character alone and an exact transcript.
\emph{Per-line speaker adherence} is the fraction of lines whose observed speaker is the requested character alone; a line in which another character also speaks counts as a failure, and text correctness is ignored.
\emph{Both assignments satisfied} requires both videos generated for a script pair to satisfy their respective scripts in full.
This last measure tests whether the output responds to the requested roles, not just whether one generated arrangement happens to be correct.

All methods are scored by the same frozen evaluator.
Lines lacking sufficient visible evidence of the speaker remain in the evaluation denominator but do not count as successes.

\subsection{Experimental setup}
\label{sec:experiment_setup}

\vspace{4pt}\noindent
\textbf{Baselines.}
We compare with three native (unmodified) joint audio--video generators, LTX-2.3, MOVA-360p, and Ovi~\cite{hacohen2026ltx2,mova2026,low2025ovi}, hereafter LTX, MOVA, and Ovi, each run with its released sampling configuration and resolution on the same image--script inputs.
MOVA uses its 360p checkpoint, and Ovi uses its released 5- and 10-second checkpoints.

\vspace{4pt}\noindent
\textbf{Our method.}
We apply visual references and contrastive script guidance to frozen LTX-2.3 and MOVA-360p, without any training.
LTX uses the 22B distilled model in BF16, with eight first-stage and three second-stage updates at 24\,fps.
Images keep their aspect ratios at an area of at least $1536\!\times\!1024$ pixels. Clips contain 121 or 241 frames.
References are built automatically from the first frame and the character descriptions, and no method receives target audio, video, or utterance timestamps.
Our method and its ablations share the initial video and audio noise of native LTX-2.3 for every test input, so differences between them come from the conditioning alone.
MOVA retains its released 360p configuration, 50 sampling updates, and native classifier-free guidance, with attention to the references restricted as described in \cref{sec:method} and reference times determined from script word counts. We run native MOVA and MOVA with our method on the same 864 test inputs using matched random seeds, and evaluate both with the same scoring rules.

\subsection{Main results}
\label{sec:main_results}

\Cref{tab:main_results} compares our method on LTX with native LTX, MOVA, and Ovi on all 864 image--script test inputs.

\begin{table}[t]
\centering
\small
\setlength{\tabcolsep}{3.5pt}
\caption{\textbf{Comparison with joint audio--video generators.}
Ours conditions the frozen LTX-2.3 without training.
Each method generates one video for each of the 864 image--script test inputs.
Whole-script adherence and exact transcript are computed over these 864 videos, per-line speaker adherence over their 3,024 dialogue lines, and both assignments satisfied over the 384 script pairs.
All entries are percentages; higher is better.}
\label{tab:main_results}
\begin{tabular*}{\linewidth}{@{\extracolsep{\fill}}lrrrr@{}}
\toprule
& Whole- & Per-line & Both & Exact \\
Method & script & speaker & assign. & transcr. \\
\midrule
MOVA-360p & 1.5 & 32.8 & 0.0 & 26.9 \\
Ovi & 0.0 & 15.6 & 0.0 & 68.2 \\
LTX-2.3 & 15.5 & 41.5 & 3.6 & \textbf{91.0} \\
\midrule
Ours (on LTX-2.3) & \textbf{27.1} & \textbf{52.1} & \textbf{12.0} & 90.5 \\
\bottomrule
\end{tabular*}
\end{table}

\vspace{4pt}\noindent
\textbf{Accurate words do not ensure correct roles.}
LTX-2.3 reproduces the dialogue word for word in 91.0\% of test videos. The rate drops to 15.5\% when we also require each line to be spoken by its designated character alone. For each script pair, we give the model the same image and dialogue twice and change who should say the lines. LTX-2.3 gets every word and every speaker right in both videos for only 14 of 384 pairs. MOVA and Ovi each pass zero pairs.

\begin{figure*}[t]
\centering
\includegraphics[width=\textwidth]{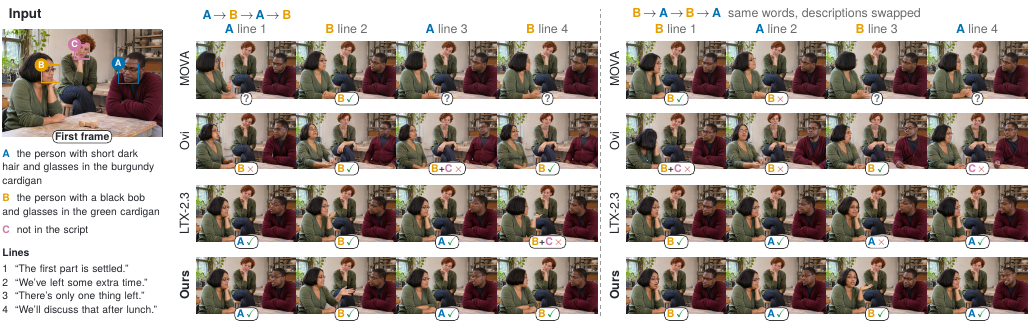}
\caption{\textbf{Comparison with joint audio--video generators.}
One test image and dialogue under two alternative speaker assignments; C has no lines.
Frames are taken at the temporal midpoint of each line. Labels indicate the speakers identified by our evaluator; ``?'' marks lines where the generated video provides insufficient visible evidence to identify the speaker.
MOVA also generates dialogue that differs from the requested script.
Only our method follows both assignments.}
\label{fig:baselines}
\end{figure*}

\vspace{4pt}\noindent
\textbf{Our method follows the requested conversation.}
Relative to native LTX, our method improves whole-script adherence by 75\% and per-line speaker adherence by 10.6 percentage points, while keeping exact transcripts comparable.
The largest relative gain is in satisfying both assignments: our method does so in 3.3 times as many script pairs as native LTX, demonstrating greater control over the roles enacted in the same scene.
\Cref{fig:baselines} shows a three-person example in which only our method follows both assignments.

\begin{figure}[t]
\centering
\includegraphics[width=\linewidth]{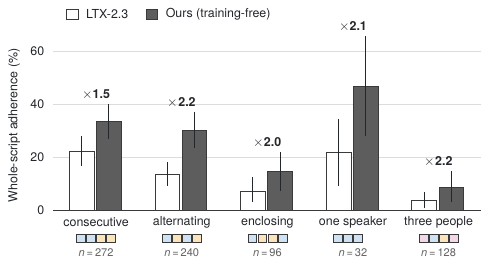}
\caption{\textbf{Gains across speaker arrangements.}
Whole-script adherence of native LTX and our method on the 768 main test inputs, grouped by speaker arrangement (\cref{sec:benchmark}); labels give the relative improvement of our method.
Whiskers are 95\% bootstrap intervals over source families.}
\label{fig:arrangements}
\end{figure}

\vspace{4pt}\noindent
\textbf{Gains hold across speaker arrangements.}
Our method improves whole-script adherence across all speaker arrangements, more than doubling it on alternating turns and in three-person scenes (\cref{fig:arrangements}).

\begin{table}[t]
\caption{\textbf{Whole-script adherence (\%) by speaker description.}
The rows partition all 864 test inputs by how the script identifies the speakers.
Gender-based descriptions occur among the reworded scripts used in the description comparison.
Text only uses contrastive script guidance alone, corresponding to ``w/o visual references'' in \cref{tab:ablations}.}
\label{tab:speaker_descriptions}
\centering
\small
\setlength{\tabcolsep}{3.5pt}
\begin{tabular*}{\linewidth}{@{\extracolsep{\fill}}lrrrr@{}}
\toprule
Description & Inputs & Native & Text only & Ours (full) \\
\midrule
Appearance       & 426 & 19.5 & 31.7 & \textbf{32.4} \\
Position         & 262 & 13.0 & 24.0 & \textbf{25.6} \\
Visible relation & 160 &  5.6 & 10.0 & \textbf{11.9} \\
Gender term      &  16 & 50.0 & \textbf{68.8} & 62.5 \\
\bottomrule
\end{tabular*}
\end{table}

\vspace{4pt}\noindent
\textbf{Speaker descriptions.}
Even with direct spatial descriptions, native LTX follows only 13.0\% of scripts.
Our method raises this to 25.6\% and also improves adherence for descriptions based on appearance or visible relations (\cref{tab:speaker_descriptions}).
With the same image, dialogue, speaker assignments, and sampling seeds, changing the descriptions rescues seven native LTX failures and reverses two successes.
In 24 of the 48 matched comparisons between original and reworded scripts, native LTX reproduces the exact transcript under both descriptions and fails speaker adherence on the same line in both outputs.

\subsection{Ablation study}
\label{sec:ablations}

\begin{table}[t]
\centering
\small
\setlength{\tabcolsep}{3.5pt}
\caption{\textbf{Ablation of our method on LTX.}
Each variant removes or replaces one component; all rows share the test inputs, initial noise, and evaluator of \cref{tab:main_results}.
All entries are percentages.}
\label{tab:ablations}
\begin{tabular*}{\linewidth}{@{\extracolsep{\fill}}p{0.40\linewidth}rrrr@{}}
\toprule
& Whole- & Per-line & Both & Exact \\
Variant & script & speaker & assign. & transcr. \\
\midrule
Ours (full) & \textbf{27.1} & \textbf{52.1} & \textbf{12.0} & \textbf{90.5} \\
\midrule
w/o visual references & 26.0 & 51.4 & 10.4 & \textbf{90.5} \\
\raggedright w/o contrastive script guidance & 17.4 & 44.8 & 5.2 & 90.4 \\
\midrule
\raggedright references w/o speaking states & 23.5 & 49.5 & 8.9 & 89.8 \\
\raggedright word-count reference schedule & 24.0 & 50.2 & 8.6 & 90.3 \\
\bottomrule
\end{tabular*}
\end{table}

\begin{figure}[t]
\centering
\includegraphics[width=\linewidth]{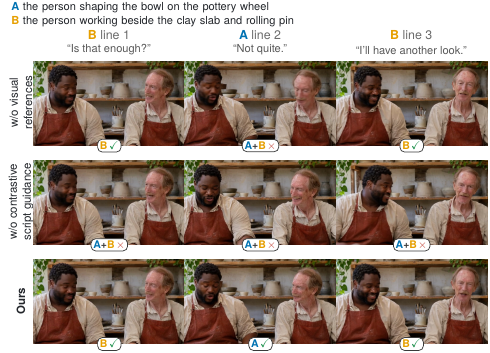}
\caption{\textbf{Joint conditioning resolves shared errors.}
A test script followed in full only by our combined method; all rows share the image, script, and initial noise.
Without visual references, the listener joins line 2; without contrastive script guidance, both people take part in every line.
A+B denotes participation within a line, not necessarily simultaneous speech.}
\label{fig:components}
\end{figure}

\vspace{4pt}\noindent
\textbf{Joint conditioning resolves shared errors.}
Removing either component lowers all three adherence measures (\cref{tab:ablations}).
Beyond these aggregate gains, the combination produces 17 additional fully adherent videos on inputs where both individual components violate the script; choosing between their outputs cannot recover these successes.
In most of these cases, both components already produce the exact transcript but misassign at least one common line: the combination resolves a shared speaker-assignment error rather than merely improving the words (\cref{fig:components}).

\vspace{4pt}\noindent
\textbf{Correcting who speaks and who remains silent.}
Adding visual references to contrastive script guidance helps keep other characters silent when the designated speaker talks, and can also replace a wrong speaker with the designated one.

\vspace{4pt}\noindent
\textbf{Speaking states matter.}
Replacing the edited references with the unedited first frame preserves the reference-conditioning procedure but removes the requested speaking and listening states.
Both conditions provide additional images of the same characters, so this comparison tests the value of depicting their assigned activity rather than merely repeating their identities.
Compared with repeating the unedited first frame, the edited references improve whole-script adherence by 3.6 percentage points and satisfy both assignments in 12 additional script pairs.

\vspace{4pt}\noindent
\textbf{Generation supplies the reference schedule.}
Compared with placing references by word counts at a fixed sampling update, our attention-based schedule improves whole-script adherence by 3.1 percentage points and satisfies both assignments in 13 additional script pairs.
Our schedule is read from the generator's own audio-to-text attention during denoising, without user timestamps or a preliminary generated clip.

\vspace{4pt}\noindent
\textbf{Inference cost.}
On LTX, the combination locates utterances from the current sampling state and applies visual references within the same sampling trajectory.
Per clip, the combination uses 23 model forward passes, including those used for audio-to-text attention readouts. This adds five passes to contrastive script guidance alone while keeping the same 11 sampling updates.
The median paired wall-clock overhead over contrastive script guidance alone ranges from 12\% to 26\% across GPU and clip-length groups, measured after the reference images are ready (see Appendix~C).

\subsection{Motion and audiovisual quality}
\label{sec:quality_results}

Our method improves speaker adherence with little change in motion and synchronization scores. Across all 864 test videos, motion smoothness measured with AMT~\cite{huang2024vbench} is 0.9946 for our method versus 0.9947 for native LTX, while DEVIL motion dynamics~\cite{liao2024devil} are 0.203 versus 0.201. We assess audiovisual synchronization with SyncNet~\cite{chung2016syncnet}, which estimates the temporal misalignment between speech and visible lip movements; smaller absolute shifts indicate closer alignment. On the 1,270 corresponding dialogue lines measurable for both methods, the mean absolute shift is nearly unchanged: 188.8\,ms for our method versus 188.3\,ms for native LTX.

\subsection{Speaker control on MOVA}
\label{sec:mova_transfer}

\begin{table}[t]
\centering
\small
\caption{\textbf{Speaker control transfers to MOVA.}
Per-line speaker adherence (\%) of native MOVA and our method on MOVA over the 864 test inputs, by test subset.
The four rows cover 3,024, 1,296, 1,728, and 448 dialogue lines, respectively; the three-person subset spans both durations.
Gains are percentage points, calculated before rounding.}
\label{tab:mova_transfer}
\begin{tabular*}{\linewidth}{@{\extracolsep{\fill}}lrrr@{}}
\toprule
Test subset & MOVA & Ours (on MOVA) & Gain \\
\midrule
All test inputs & 32.8 & \textbf{37.1} & +4.3 \\
5\,s & 35.1 & \textbf{40.0} & +4.9 \\
10\,s & 31.0 & \textbf{35.0} & +3.9 \\
Three-person scenes & 20.8 & \textbf{25.4} & +4.7 \\
\bottomrule
\end{tabular*}
\end{table}

The visual and textual control principle also improves speaker assignment on MOVA's separate video and audio networks.
Using the adaptation in \cref{sec:method}, per-line speaker adherence improves by 13.2\% relative to native MOVA across the full test set (\cref{tab:mova_transfer}).
The gain holds at both clip durations and reaches 4.7 percentage points in three-person scenes.
All lines are spoken by their designated characters alone in 32 videos, up from 24 with native MOVA. Relative to native MOVA, the exact-transcript rate decreases by 4.7 percentage points and whole-script adherence by 0.2 percentage points.
On 431 matched 10\,s test inputs timed through audiovisual decoding, the MOVA combination takes $1.77\times$ as long as native generation (see Appendix~C).
Appendix~B reports additional speaker, transcript, and audiovisual measurements.

\section{Limitations}
\label{sec:discussion}

We hypothesize that the models' learned priors can favor a plausible continuation of the scene over the script's specific speaker assignments. Our method reinforces these assignments, but the generator still determines framing and motion. A designated speaker can leave the frame while speaking, and a character absent from the first frame can enter and take a turn. Additional characters appeared even when we asked the model to keep the camera fixed or to retain only the original cast.

In some generated clips, the speaker leaves the frame or their lip movements do not match the audio, leaving insufficient visible evidence of who is speaking. When viewing individual clips, we could sometimes recognize the speaker by voice despite these issues. Other clips show an on-screen character moving their mouth during off-screen dialogue. Lines lacking sufficient visible evidence of the speaker remain in the adherence denominator, and we report audiovisual synchronization separately.

\vspace{4pt}\noindent\textbf{Ethical considerations:} This paper is a technical exploration of an interesting
failure mode  in existing joint audio-video generators and how to overcome it.
While these generators have many beneficial applications, we acknowledge
that they (like many algorithms in computer vision) can be used to create ``deep fakes" to spread misinformation
or other harm. We also acknowledge that in synthesizing a voice for a person based on a static image, the model may rely on perceived properties of that person, such as gender and race. This could promote problematic assumptions and stereotypes that 
 how someone sounds can be inferred from what they look like. 
Although it is beyond the scope of this paper,
studying whether models reproduce these stereotypes, how they relate to humans' stereotypes,
and how to mitigate harm from them is important future work.

\section{Conclusion}
\label{sec:conclusion}

We presented a training-free method that combines visual references with contrastive script guidance to control who says each line in videos generated from a first frame and a script.
We also constructed a benchmark whose paired scripts preserve the image and spoken words while changing speaker assignments, testing whether generators respond to the requested roles.
On this benchmark, our method improves whole-script adherence on LTX by 75\% relative to native generation and more than triples the rate of satisfying both assignments; on MOVA, it improves per-line speaker adherence by 4.3 percentage points over native generation.
The combination also corrects speaker-assignment errors that neither component resolves alone on LTX, demonstrating the complementary value of visual and textual grounding for dialogue control.

\section*{LLM Usage Statement}
The authors developed the research ideas and directed the study, using OpenAI Codex and Anthropic Claude to assist with designing, implementing, and running experiments and analyzing the results. The tools also assisted with drafting and refining figures during manuscript preparation.
The authors reviewed the experimental designs, code, and analyses and made the final scientific decisions.
OpenAI’s image generation tool was used to generate some of the benchmark’s input images.

\clearpage
\maketitlesupplementary
\appendix
\raggedbottom

\section{Implementation details}
\label{sec:supp_instantiations}

All videos generated by LTX, MOVA, and Ovi use a single NVIDIA H100 GPU.

\paragraph{Character grounding.}
The face detector supplied with LivePortrait locates candidate faces, and Gemma~3 12B~\cite{team2025gemma} associates the script's character descriptions with them.

\paragraph{Counter-scripts.}
We change the speaker descriptions attached to dialogue lines while keeping all spoken words and scene descriptions unchanged.
For multiple speakers, we list their distinct descriptions in order of first occurrence and replace each with the next, wrapping the last back to the first.
When all lines are assigned to one speaker, we instead replace that speaker's description with ``another person in the image.''

\paragraph{Reference noise.}
Both backbones use $\eta=1/4$ in \cref{eq:reference_path}, keeping references less noisy than the generated video to retain the depicted speaking and listening cues.
The reference noise level is $\sigma_k/4$ and decreases with the sampling schedule; the reference tokens receive timestep conditioning at this same reduced noise level.
We draw independent Gaussian noise $\epsilon_j$ for each reference placement and hold it fixed within each sampling stage, resampling it for stage two on LTX.

\paragraph{LTX timing and sampling.}
We use the released eight-update first stage and three-update second stage.
We set $\lambda_k=2$ in the first seven updates of stage one and $\lambda_k=0$ in all remaining updates; activated references remain available through stage two.
Starting before the fourth update of stage one, we read audio-to-text attention from layer 25, head 30 (zero-based).
For each line, the candidate interval spans audio tokens whose scores in \cref{eq:utterance_readout} reach at least half the line's peak.
We round the interval midpoints to output frame times $\tau_j$.
We accept the first readout whose intervals have positive duration, follow script order without overlap, and map to distinct reference frames.
We then activate the references at these times and keep their placements fixed for the rest of generation.
If no readout is valid by the eighth update, we instead use the midpoints of the word-count intervals defined below.

\paragraph{LTX reference access.}
We associate each video or audio token with an interval in clip time according to the backbone's temporal compression; video tokens at the same temporal position share this interval.
For reference $j$, video tokens at the temporal position nearest $\tau_j$ and at the immediately preceding and following positions can attend to its reference tokens.
Audio tokens can attend to the same reference when their clip-time intervals overlap this three-position window.
In the reverse direction, reference tokens attend to audio within the same window.
They attend to the entire generated video in layers $0,4,\ldots,44$ of the 48-layer network, and only to video tokens within the window in the other layers.
The second stage inherits the reference positions; its reference images are decoded from the reference latents at the end of stage one and re-encoded for stage two.
Both stages retain their native noise schedules.

\paragraph{MOVA reference timing.}
For line $j$ with $w_j$ words, we assign the interval
\begin{equation}
[a_j,b_j]=\left[
T\frac{\sum_{i=1}^{j-1}w_i}{\sum_{i=1}^{J}w_i},
T\frac{\sum_{i=1}^{j}w_i}{\sum_{i=1}^{J}w_i}
\right].
\end{equation}
Here $T=N/24$ is the clip duration in seconds, with $N=121$ and $N=241$ frames at 24 fps for the 5 s and 10 s settings, respectively.

\paragraph{MOVA reference access.}
MOVA uses a high-noise video network early in sampling and a low-noise video network later; both communicate with the audio network through cross-attention modules.
We assign each generated video or audio token to the line interval $[a_j,b_j]$ with which its clip-time interval has the greatest overlap, excluding video tokens for the fixed first frame.
Each reference takes its temporal positional encoding from the video tokens nearest its line's interval midpoint, both in video self-attention and in cross-modal attention.
Video tokens assigned to line $j$ attend to reference $j$ through self-attention; audio tokens assigned to that line attend to the same reference through video-to-audio cross-attention.
Reference tokens in turn attend to the video and audio tokens assigned to their line.
In every fourth block of both the high-noise and low-noise video networks, reference tokens can instead attend to the entire generated video, while their access to audio remains restricted to their line.
All attention connections among the generated video and audio tokens are retained.
References are available at every sampling update.

\paragraph{MOVA prediction update.}
Let $c_{\mathrm{neg}}$ be the backbone's native negative prompt, distinct from the speaker-reassigned counter-script $c^-$.
With the native guidance coefficient of 5, the combined prediction is
\begin{equation}
\begin{aligned}
\widetilde D_k^m={}&D_\theta^m(y_k,t_k;c_{\mathrm{neg}},\mathcal R_k)\\
&+5\big[D_\theta^m(y_k,t_k;c^+,\mathcal R_k)\\
&\hspace{1.5em}-D_\theta^m(y_k,t_k;c_{\mathrm{neg}},\mathcal R_k)\big]\\
&+\lambda_k\Delta_{k,\varnothing}^m.
\end{aligned}
\end{equation}
Here $\Delta_{k,\varnothing}^m$ is the reference-free script contrast defined in \cref{eq:script_contrast}.
For both modalities, $\lambda_k=2$ during updates 1--44 of 50 and $\lambda_k=0$ during the remaining six updates.

\section{Additional MOVA measurements}
\label{sec:supp_mova_results}

Joint conditioning improves speaker assignment while attribution coverage and the mean absolute audiovisual shift remain close to native MOVA (\cref{tab:supp_mova_task}).

\begin{table}[!htbp]
\centering
\small
\caption{\textbf{Speaker coverage and audiovisual measurements on MOVA.}
\emph{All speakers correct} counts videos in which every line is spoken by its designated character alone, irrespective of transcript accuracy.
Video-level metrics use all 864 outputs per method; attribution coverage is the fraction of the 3,024 lines with a definite speaker judgment.
Mean absolute AV shift averages SyncNet's estimated absolute time offsets between speech and visible lip movements over the 560 lines measurable for both methods.
Higher DEVIL scores indicate more motion, not necessarily better perceptual quality.}
\label{tab:supp_mova_task}
\begin{tabular*}{\linewidth}{@{\extracolsep{\fill}}lrr@{}}
\toprule
Measure & Native & Ours \\
\midrule
All speakers correct (videos) $\uparrow$ & 24 & 32 \\
Mean WER $\downarrow$ & 0.196 & 0.251 \\
Attribution coverage (\%) & 73.2 & 72.2 \\
\midrule
AMT motion smoothness $\uparrow$ & 0.9920 & 0.9919 \\
DEVIL motion dynamics & 0.214 & 0.198 \\
Mean absolute AV shift (ms) $\downarrow$ & 202.0 & 200.5 \\
\bottomrule
\end{tabular*}
\end{table}

\section{Inference time}
\label{sec:supp_inference_time}
Joint conditioning takes $1.55\times$ and $1.78\times$ as long as native generation on LTX and MOVA, respectively (\cref{tab:supp_inference_time}).
Compared with the text-only ablation, joint conditioning takes 24\% longer on LTX and 31\% longer on MOVA.
These relative times are medians of ratios computed for matched inputs at the same output resolution.

\begin{table}[!htbp]
\centering
\small
\setlength{\tabcolsep}{3pt}
\caption{\textbf{Generation time on matched inputs.}
Median seconds per clip.
Text only uses contrastive script guidance alone.
LTX timings start with reference images ready and end at file export; MOVA timings start after image preprocessing and end at audiovisual decoding.}
\label{tab:supp_inference_time}
\begin{tabular*}{\linewidth}{@{\extracolsep{\fill}}lrrr@{}}
\toprule
Backbone, duration, GPU & Native & Text only & Ours \\
\midrule
LTX, 10\,s, H100 & 102.0 & 128.2 & 159.3 \\
MOVA, 10\,s, H100 & 824.6 & 1114.6 & 1459.6 \\
\bottomrule
\end{tabular*}
\end{table}

\section{Additional LTX comparisons}
\label{sec:supp_ltx_comparisons}

We compare joint conditioning with native LTX and with ablations of our two components, using the automatic evaluator in \cref{sec:benchmark}. All comparisons use the same image--script inputs and matched initial video and audio noise.

\paragraph{Corrections across source families.}
Relative to native LTX, joint conditioning corrects more whole-script violations than it introduces, with additional successes spanning 71 source families (\cref{tab:supp_ltx_changes}).
The full method also corrects more violations than it introduces relative to either component ablation.

\begin{table}[!htbp]
\centering
\small
\caption{\textbf{Whole-script changes on matched LTX inputs.}
Each row compares the full method with the native baseline or a component ablation, counting matched inputs where one achieves whole-script adherence and the other has an observed speaker or transcript error.}
\label{tab:supp_ltx_changes}
\begin{tabularx}{\linewidth}{@{}Xrr@{}}
\toprule
Baseline / ablation & \shortstack{Ours succeeds;\\other fails} & \shortstack{Other succeeds;\\ours fails} \\
\midrule
Native LTX & 105 & 15 \\
Text only & 28 & 14 \\
Visual references only & 95 & 23 \\
\bottomrule
\end{tabularx}
\end{table}

\paragraph{Resolving shared errors.}
Joint conditioning completes scripts that neither component completes alone (\cref{tab:supp_shared_errors}).

\begin{table}[!htbp]
\centering
\small
\caption{\textbf{Successes beyond the individual components on LTX.}
The components are contrastive script guidance alone and visual references alone. Success requires whole-script adherence under the automatic evaluator. Counts refer to image--script inputs; the first row spans 16 source families.}
\label{tab:supp_shared_errors}
\begin{tabularx}{\linewidth}{@{}>{\raggedright\arraybackslash}Xr@{}}
\toprule
Outcome & Count \\
\midrule
Both components fail; combination succeeds & 17 \\
\addlinespace[3pt]
Of these: both components have exact transcripts but misassign at least one common line & 13 \\
\addlinespace[3pt]
Both components succeed; combination fails & 2 \\
\bottomrule
\end{tabularx}
\end{table}

Two annotators independently review both components and their combination on all 19 inputs in this comparison (\cref{sec:supp_human}).
Both confirm whole-script adherence for all 17 combination outputs identified as successes by the automatic evaluator.
In nine of these successes, spanning nine source families, both annotators confirm that the two component outputs reproduce every word correctly but misassign at least one common line.

\paragraph{Correcting speakers and keeping listeners silent.}
Visual references both prevent other characters from joining a line and replace an incorrect speaker with the designated one (\cref{tab:supp_line_changes}).
For both error types, adding visual references corrects more lines than it makes incorrect.

\begin{table}[!htbp]
\centering
\small
\caption{\textbf{Visual-reference ablation on LTX.}
Counts compare joint conditioning with the ablation without visual references.
\emph{Errors corrected} counts lines with the listed error that become correct; \emph{New errors} counts previously correct lines that acquire it.
A correct line is spoken by its designated character alone.}
\label{tab:supp_line_changes}
\begin{tabularx}{\linewidth}{@{}Xrr@{}}
\toprule
Speaker error & \shortstack{Errors\\corrected} & \shortstack{New\\errors} \\
\midrule
Other characters join the designated speaker & 52 & 28 \\
\addlinespace[2pt]
A wrong character speaks instead of the designated speaker & 25 & 6 \\
\bottomrule
\end{tabularx}
\end{table}

\section{Human evaluation}
\label{sec:supp_human}

Three human annotators evaluate 275 videos, with each video independently reviewed by two annotators. The same pair reviews all methods for a matched input, with method identities hidden.

\paragraph{Human validation of speaker scores.}
We validate the speaker evaluator on 130 videos containing 455 dialogue lines, drawn from 30 LTX and 20 MOVA inputs with distinct source families.
Inputs are stratified by real or generated first frames, character layout, and clip duration.
Annotators identify who speaks each line using portraits of the participants from the first frame, and check the spoken words against the requested dialogue.
The requested assignments and automated scores are hidden.
We compare the annotated speakers with the requested assignments.
The two annotators agree on whether a line passes in 95.2\% of cases.
Human confirmation rates for automatically accepted speaker assignments are 95.7--98.7\% on LTX and 91.4--96.0\% on MOVA (\cref{tab:supp_human_evaluator}).

\begin{table}[!htbp]
\centering
\small
\caption{\textbf{Human validation of automated speaker decisions.}
A line passes when its designated character is identified as the sole speaker.
Unresolved speaker assignments count as non-pass.
\emph{Agreement} is the percentage of human judgments matching the automatic pass/non-pass decision.
For automatically accepted lines, \emph{Confirmation} reports the percentage of human judgments that also pass, with confirming/total judgments in parentheses.
Each line contributes two judgments.}
\label{tab:supp_human_evaluator}
\begin{tabular*}{\linewidth}{@{\extracolsep{\fill}}lrr@{}}
\toprule
Condition & \shortstack{Agreement\\(\%)} & \shortstack{Confirmation\\(\%)} \\
\midrule
\multicolumn{3}{l}{\textit{LTX: 105 lines per condition}} \\
Native & 91.9 & 98.7 (77/78) \\
Text only & 94.8 & 95.7 (88/92) \\
Joint conditioning & 93.8 & 95.7 (88/92) \\
\midrule
\multicolumn{3}{l}{\textit{MOVA: 70 lines per condition}} \\
Native & 92.1 & 96.0 (48/50) \\
Joint conditioning & 85.7 & 91.4 (53/58) \\
\bottomrule
\end{tabular*}
\end{table}

\begin{samepage}
\paragraph{Perceptual quality.}
We assess quality on 60 LTX inputs from distinct source families, including the 30 above, and the same 20 MOVA inputs.
Annotators flag noticeable defects in motion, appearance, synchronization, or audio at normal playback speed, and separately indicate which LTX output they prefer for head and body motion.
On LTX, joint conditioning and native generation have similar perceptual defect rates, and most head and body motion judgments indicate no noticeable difference (\cref{tab:supp_human_quality}).
On MOVA, annotators report more perceptual defects with joint conditioning than with native generation.

\end{samepage}
\begin{table}[!htbp]
\centering
\small
\caption{\textbf{Human assessment of perceptual quality.}
(a) Rates of noticeable audiovisual issues and uncertain judgments, from 120 annotations per LTX condition and 40 per MOVA condition.
(b) Head and body motion preferences on LTX, with 120 judgments per comparison: Win favors joint conditioning, Loss favors the comparator, and Tie indicates no noticeable difference.}
\label{tab:supp_human_quality}
\begin{tabular*}{\linewidth}{@{\extracolsep{\fill}}lrr@{}}
\toprule
\multicolumn{3}{l}{\textbf{(a) Audiovisual quality}} \\
Condition & Issues (\%) & Uncertain (\%) \\
\midrule
\multicolumn{3}{l}{\textit{LTX}} \\
Native & 23.3 & 2.5 \\
Text only & 20.0 & 0.0 \\
Joint conditioning & 24.2 & 1.7 \\
\midrule
\multicolumn{3}{l}{\textit{MOVA}} \\
Native & 45.0 & 2.5 \\
Joint conditioning & 65.0 & 0.0 \\
\bottomrule
\end{tabular*}
\medskip

\begin{tabular*}{\linewidth}{@{\extracolsep{\fill}}lrrrr@{}}
\toprule
\multicolumn{5}{l}{\textbf{(b) Motion preference counts}} \\
Ours vs. & Win & Tie & Loss & Uncertain \\
\midrule
Native LTX & 15 & 62 & 20 & 23 \\
Text only & 5 & 82 & 10 & 23 \\
\bottomrule
\end{tabular*}
\end{table}

\end{document}